\documentclass[runningheads]{llncs}
\usepackage[T1]{fontenc}
\usepackage{amsmath,amssymb}
\usepackage{graphicx}
\usepackage{booktabs}
\usepackage{cite}
\usepackage{multirow}
\usepackage{tcolorbox}
\usepackage[skip=3pt]{subcaption}
\usepackage[ruled,vlined]{algorithm2e}
\usepackage[accsupp]{axessibility}
\usepackage[hidelinks,pdfencoding=auto]{hyperref}
\begin{document}
\title{Seeing Only What Exists: Visibility-Aware Contrastive Learning for Concept-Level Hallucination in Vision--Language Models}
\titlerunning{Seeing Only What Exists}
\author{Hikaru Shijo\inst{1} \and Yutaka Yoshihama\inst{1} \and
  Yasunori Ishii\inst{2} \and Takayoshi Yamashita\inst{3}}
\authorrunning{H. Shijo et al.}
\institute{Panasonic Automotive Systems Co., Ltd. \and
  Panasonic Holdings Corporation \and
  Chubu University\\[0.4em]
  \email{\{shijo.hikaru,yoshihama.yutaka,ishii.yasunori\}@jp.panasonic.com}\\
  \email{takayoshi@fsc.chubu.ac.jp}}
\hypersetup{pdftitle={Seeing Only What Exists: Visibility-Aware Contrastive Learning for Concept-Level Hallucination in Vision–Language Models},
  pdfauthor={Hikaru Shijo, Yutaka Yoshihama, Yasunori Ishii, Takayoshi Yamashita}}
\maketitle

\begin{figure}[t]
  \centering
  \begin{center}
  \includegraphics[width=0.8\linewidth]{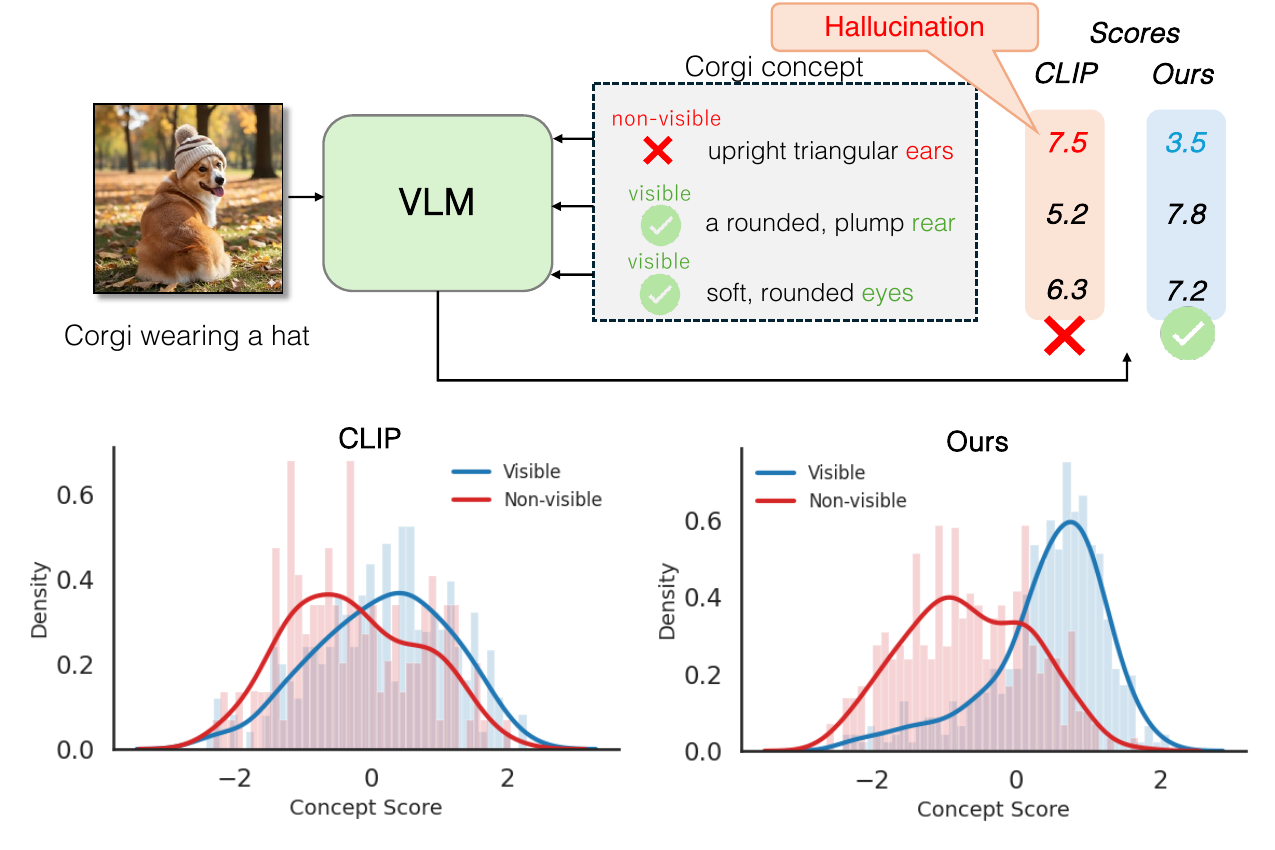}
  \vspace*{-0.8cm}
\end{center}
  \caption{Concept-level hallucination in VLMs. Models assign high
confidence to non-visible concepts and ignore visibility.
Our method suppresses such errors via visibility-aware learning.}
  \label{fig:intro_motivation}
\end{figure}

\begin{abstract}
 Vision--Language Models (VLMs) such as CLIP achieve strong performance in zero-shot recognition, but often suffer from hallucination, assigning high confidence to visual attributes absent from the image. This issue arises because conventional contrastive learning optimizes only relative similarity between positive and negative pairs and does not explicitly penalize alignment with absent concepts. In this work, we propose a fine-tuning framework to mitigate hallucination in VLMs. Based on concept visibility scores predicted by a large vision--language model (LVLM), we introduce a contrastive learning objective with soft concept visibility that aligns image embeddings with visually supported concepts while suppressing responses to likely invisible ones. Experiments on CUB and Oxford-IIIT Pet show that the proposed method effectively reduces hallucinated attributes while improving classification performance.
\end{abstract}

\section{Introduction}
\label{sec:intro}

Vision–Language Models (VLMs) such as CLIP~\cite{radford2021clip} and ALIGN~\cite{jia2021scaling} achieve strong zero-shot and downstream performance by contrastively aligning images and text in a shared space, and now serve as general-purpose foundations for vision–language understanding.

However, despite their strong performance, their predictions are often not sufficiently grounded: CLIP can assign high confidence to concepts weakly supported—or entirely absent—in the image~\cite{tang2023lemons,yuksekgonul2023bows,liu2024investigating}.
A key cause is over-reliance on global features and language co-occurrence, conflating visually observed evidence with language priors~\cite{tang2023lemons,yuksekgonul2023bows,liu2024investigating}.
To improve downstream performance, CLIP is often adapted through fine-tuning, with methods such as FLYP~\cite{Goyal_2023_CVPR} showing the benefit of continuing contrastive learning.
More recently, several approaches incorporate external concept knowledge—e.g., LLM/LVLM-generated prompts or explicitly defined part-level concepts~\cite{tang2025deal,saha2024improved}—to provide finer-grained semantic guidance during adaptation.
However, introducing such concepts without verifying their visual evidence can itself lead to concept-level hallucination, where the model confidently predicts concepts that are not actually visible.
Prior work mainly focuses on object-level hallucination,
while part-level concepts (e.g., ears, legs, tails) remain underexplored.
However, such parts are often occluded or absent in real images,
making them particularly prone to hallucination.
We hypothesize that part-level hallucination is partly caused by a structural issue in contrastive learning: class-associated concepts are treated
as positive for all images of the class, regardless of visibility,
reinforcing non-visible parts. To overcome this limitation, we propose visibility-aware contrastive learning, which incorporates per-image concept visibility to modulate supervision. Our method promotes alignment with visually supported concepts while suppressing responses to non-visible ones. As there are no suitable benchmarks for evaluating concept visibility,
we additionally construct new evaluation datasets for this task.
Experimental results demonstrate that our method significantly improves
concept separation (AUROC and FPR95) while improving classification accuracy. 
Our contributions are summarized as follows: 
(1) We propose visibility-aware contrastive learning that weights concept supervision using per-image visibility probabilities. 
(2) We construct new evaluation datasets for concept visibility prediction, enabling reliable evaluation of visible and non-visible concepts. 
(3) Experiments demonstrate that our method significantly improves AUROC and FPR95 while improving classification accuracy.

\section{Related Work}
\label{sec:related}

\textbf{Concept-Aware Adaptation of VLMs.}
To improve the downstream performance of vision--language models (VLMs), a number of works have explored concept-aware adaptation strategies that leverage additional textual descriptions beyond class names.
Early studies showed that continuing contrastive learning on downstream datasets can be more effective than fine-tuning image encoders with standard cross-entropy loss, as exemplified by FLYP ~\cite{Goyal_2023_CVPR}.
More recent approaches incorporate large language models (LLMs) to enrich textual supervision.
Methods such as CLIP-A and CLIP-A-self ~\cite{saha2024improved} generate attribute-level descriptions or expanded prompts to better capture fine-grained semantic information, leading to improved zero-shot and few-shot classification performance.
Other works introduce pseudo-captions or auxiliary textual descriptions to enhance the alignment between visual features and semantic concepts.
DEAL ~\cite{tang2025deal} explicitly decomposes class representations into multiple semantic concepts and encourages alignment between image regions and concept-level text embeddings.
By modeling concept-level interactions, DEAL improves fine-grained recognition and interpretability of VLM predictions.
However, it implicitly assumes that the introduced concepts are visually grounded, and does not explicitly address whether a concept is actually observable in a given image.
Despite their effectiveness, most existing concept-aware adaptation methods treat all introduced concepts as positive supervision, regardless of their visual presence.
In contrast, our approach explicitly models concept visibility during training, enabling the model to suppress non-visible concepts and produce more reliable concept-level predictions.

\textbf{Hallucination in VLMs.}
Hallucination in vision--language models (VLMs) refers to the phenomenon where models assign high confidence to objects, attributes, or concepts that are not visually present in an image.
Recent studies have shown that this issue arises not merely from missing visual evidence, but from structural biases induced by contrastive learning and statistical co-occurrence between concepts.
Tang et al.~\cite{tang2023lemons} demonstrated that VLMs are susceptible to concept association bias, leading to visually inconsistent attribute predictions.
Liu et al.~\cite{liu2024investigating} analyzed object-level hallucinations in CLIP and reported that frequently co-occurring objects tend to receive high confidence even when absent from the image.
Yuksekgonul et al.~\cite{yuksekgonul2023bows} showed that VLMs often behave in a bag-of-words manner, being insensitive to word order and compositional structure, and proposed NegCLIP by extending contrastive learning.
While these approaches improve compositionality or mitigate specific hallucination patterns, they do not explicitly consider whether a concept is visually observable in the image.
Overall, prior work has mainly studied object hallucination, concept association bias, and compositional failures in VLMs.
However, the per-image visibility of class-specific fine-grained concepts remains underexplored.
Our work addresses this gap by explicitly modeling concept visibility and suppressing non-visible concepts during training.

\begin{figure}[t]
  \centering
  \begin{center}
  \includegraphics[width=0.8\linewidth]{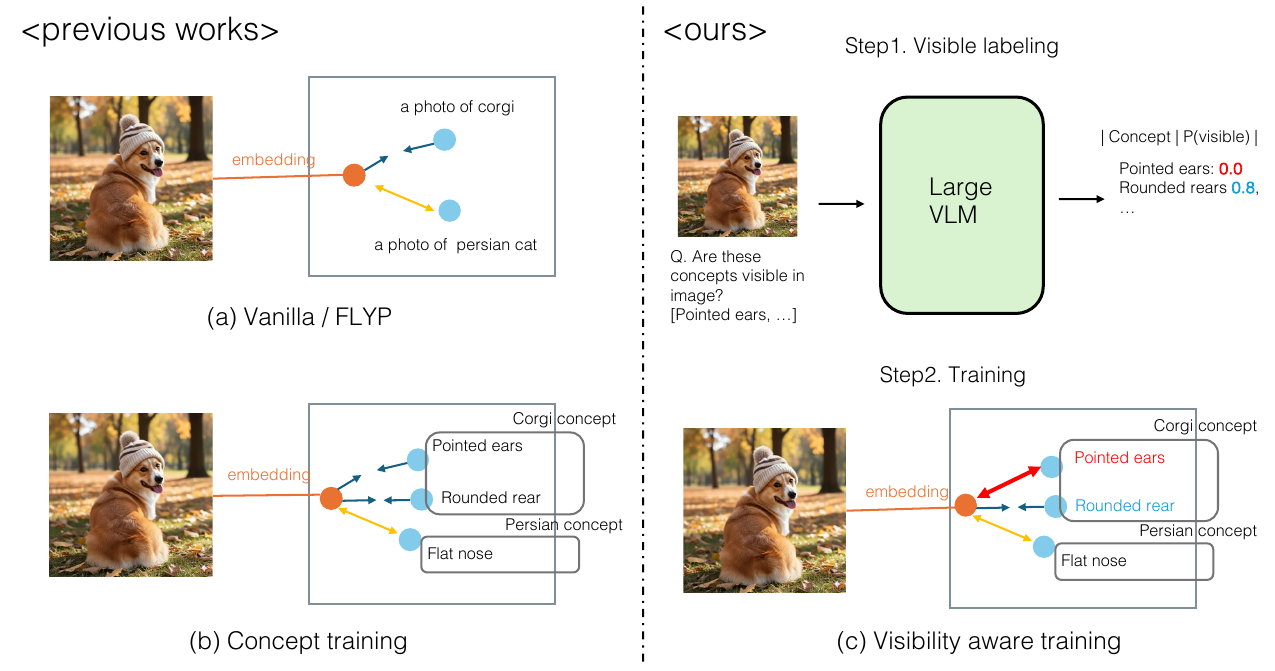}
  \vspace*{-0.6cm}
\end{center}
  \caption{
Overview of our visibility-aware concept learning framework.
Conventional approaches either rely on class-level alignment or treat all concepts equally, leading to incorrect emphasis on non-visible attributes.
In contrast, our method estimates per-image concept visibility, and incorporates it into contrastive learning to promote alignment with visible concepts while suppressing non-visible ones.
}
  \label{fig:compare_dist_class_logit}
  \end{figure}

\section{Method}
\subsection{Concept Generation}
\label{sec:concept_generation}

For each class \(y\), we generate a set of semantic concepts
$\mathcal{C}_y = \{ c_{y,k} \}_{k=1}^{K}$,
where each concept describes an attribute or part-level property of the class.
Following prior work~\cite{tang2025deal}, these concepts are automatically generated using a large language model (LLM) given the class name.
The generated concepts are shared across all images of the class and are encoded using the CLIP text encoder. 

\subsection{Concept Visibility Labeling}
\label{sec:visibility_labeling}

While the generated concepts provide rich semantic descriptions for each class, not all concepts are visually supported in every image.
To model this discrepancy, we introduce \textit{concept visibility scores}, which estimate how likely a concept is visible in a given image.
Given an image $x_i$ and a class-specific concept $c_{y_i,c}$, we obtain a visibility probability
$p_{i,c} \in [0,1]$, indicating the likelihood that the concept is visually present.
These scores are obtained by querying a large vision--language model (LVLM), which evaluates whether visual evidence corresponding to each concept exists in the image.
The resulting probabilities are treated as fixed pseudo-labels and are used only during training. Details of the prompting strategy are provided in Appendix~\ref{sec:visibility_label_generation}.

\subsection{Contrastive Loss with Soft Concept Visibility}
\label{sec:soft_vis_ctr}

We consider a mini-batch of size $B$.
Let $\mathbf{v}_i \in \mathbb{R}^D$ denote the image embedding of the $i$-th sample, and $\mathbf{t}_{j,c} \in \mathbb{R}^D$ denote the text embedding of the $c$-th concept of class $j$.
The ground-truth class index of image $i$ is denoted by $y_i$.
The similarity between an image and a concept is defined as
$s_{i,j,c} = \frac{\mathbf{v}_i^\top \mathbf{t}_{j,c}}{\tau}$,
where $\tau$ is a temperature parameter.

\noindent\textbf{Concept Visibility.}
Each image $i$ is associated with a visibility probability
$p_{i,c} \in [0,1]$,
which represents the likelihood that the $c$-th concept of the target class $y_i$ is visually present in the image.

\noindent\textbf{Negative Concepts.}
For each image $i$, inter-class negatives are defined using only the concepts
associated with other samples in the mini-batch whose class labels differ from $y_i$:
\begin{equation}
\mathcal{N}_i^{\mathrm{inter}} = \{(b,c) \mid b\in\{1,\dots,B\},\ y_b \neq y_i,\ c\in\{1,\dots,C\}\}.
\end{equation}

Our objective explicitly promotes alignment with visible target concepts weighted by $p_{i,c}$, while suppressing invisible ones through an intra-class penalty.
Specifically, we define the per-sample loss as

\begin{equation}
\mathcal{L}_{\mathrm{ctr}}^{(i)} = -\frac{1}{Z_i} \sum_{c=1}^{C} p_{i,c} \log \frac{\exp(s_{i,y_i,c})}{\mathcal{D}_{i, c}},
\label{eq:soft_vis_ctr}
\end{equation}
where the denominator $\mathcal{D}_{i, c}$ incorporates both inter-class negatives and intra-class suppression:
\begin{equation}
\begin{split}
\mathcal{D}_{i,c} = & \exp(s_{i,y_i,c}) + \sum_{(j,c')\in\mathcal{N}_i^{\mathrm{inter}}} \exp(s_{i,j,c'}) \\
& + \lambda_{\mathrm{inv}} \sum_{c'=1}^{C} (1-p_{i,c'}) \exp(s_{i,y_i,c'}).
\end{split}
\end{equation}

Here, $\lambda_{\mathrm{inv}}$ controls the strength of penalizing similarities to concepts that are likely invisible.
The normalization term is defined as $Z_i = \sum_{c=1}^{C} p_{i,c}$.
If $Z_i$ becomes too small (e.g., when all concepts are predicted invisible),
we skip such samples during training by discarding cases where $Z_i < \epsilon$,
with a small constant $\epsilon > 0$. In practice, such samples are filtered out prior to training and therefore do not affect the training process.
Finally, the overall contrastive objective is computed by averaging the per-sample loss over the mini-batch:
\begin{equation}
\mathcal{L}_{\mathrm{ctr}}
=
\frac{1}{B}
\sum_{i=1}^{B}
\mathcal{L}_{\mathrm{ctr}}^{(i)}.
\end{equation}

\paragraph{Discussion.}
Eq.~\eqref{eq:soft_vis_ctr} introduces two key design choices.
First, concept contributions are weighted by the visibility score $p_{i,c}$, allowing the model to learn from uncertain visibility supervision.
Second, the formulation includes an intra-class suppression term weighted by $(1-p_{i,c})$, which discourages high similarity to concepts predicted to be invisible.
Together, these mechanisms reduce concept hallucination while preserving standard inter-class discrimination.

\subsection{Part-Aware Augmentation}
\label{sec:part_aware_augmentation}

\begin{figure}[t]
  \centering
  \begin{center}
  \includegraphics[width=0.9\linewidth]{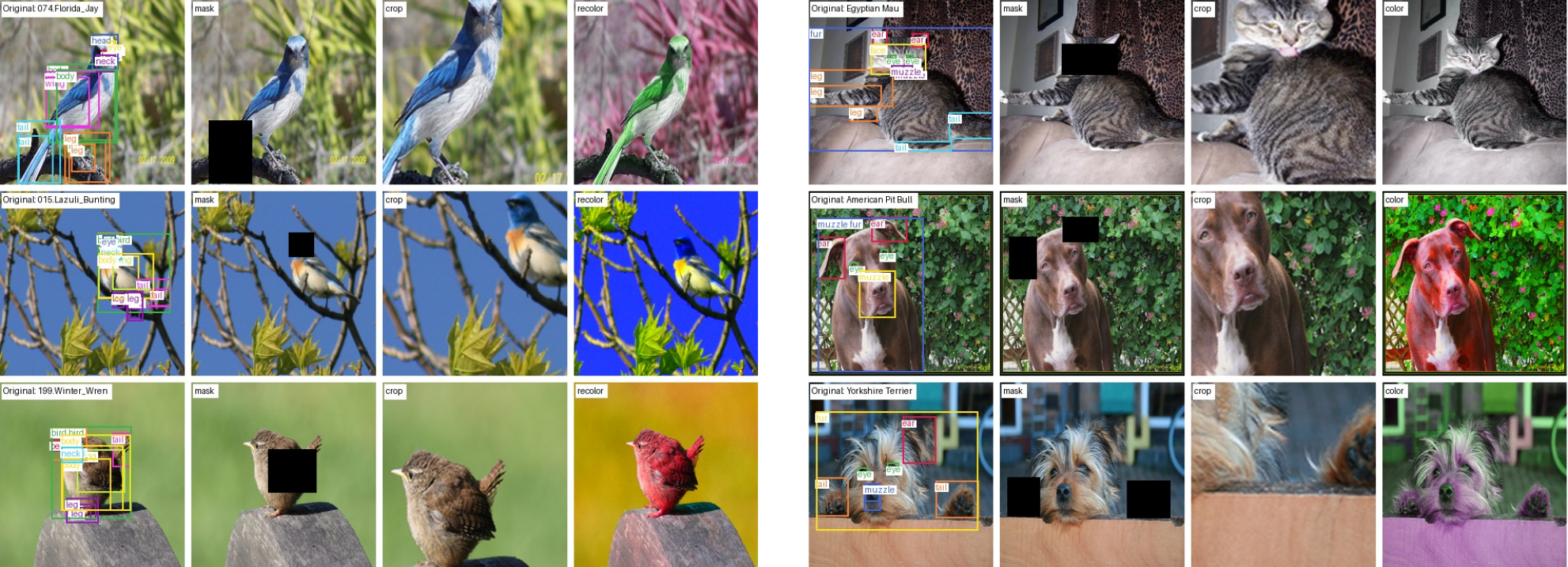}
  \vspace*{-0.6cm}
\end{center}
  \caption{Examples of part-aware augmentation. We detect concept-related regions using an open-vocabulary detector and apply masking, cropping, and mild appearance transformations to create diverse visibility conditions for concept-aware training.
}
  \label{fig:part_aware_augmentation_example}
  \end{figure}

In fine-grained recognition datasets, discriminative object parts are often visible in most training images, making it difficult to observe concepts that are absent or occluded. To increase such cases, we introduce an offline part-aware augmentation strategy based on an Open-Vocabulary Object Detector (OVOD). Specifically, we employ LLMDet~\cite{Fu_2025_CVPR} to detect semantically meaningful object regions or parts. For each image, we provide multiple class-specific concepts as open-vocabulary queries and use the resulting bounding boxes as candidate regions for augmentation. We only use the predicted region locations and do not rely on the detector labels.

Given the detected regions, we stochastically apply region-aware transformations. First, selected regions are masked with a constant color to remove visual evidence associated with specific concepts. Second, we crop the image so that some concept-related regions are partially or fully removed while keeping at least one relevant region visible. In addition, we apply mild global color jitter with a certain probability to improve robustness to illumination and color variations. We do not apply local appearance transformations, as they may introduce unrealistic artifacts. After augmentation, concept visibility scores are recomputed using an LVLM, allowing concepts that become invisible due to masking or cropping to be treated as negative signals during training.

\subsection{Inference Score}
\label{sec:inference_score}
At inference time, we compute class scores using the similarities between the image
and concept embeddings. Let $\{S_m^k\}_{m=1}^{l_k}$ denote the similarity logits
between the input image and the $l_k$ concept prompts of class $k$.
Because our training objective suppresses non-visible concepts even within the
same class, averaging all concepts may include absent or weakly supported
concepts. We therefore average the top-5 logits within each class to emphasize
visually supported concepts and reduce sensitivity to noisy ones:
\begin{equation}
\hat{k}
=
\arg\max_k
\frac{1}{5}
\sum_{m \in \mathrm{Top5}(\{S_m^k\}_{m=1}^{l_k})}
S_m^k .
\end{equation}
An aggregation ablation is provided in Appendix~\ref{sec:aggregation_ablation}.

\section{Evaluation Protocol}
\label{sec:evaluation_protocol}

We evaluate whether a VLM assigns higher confidence to concepts that are visible in an image than to concepts that are non-visible. In this paper, \textit{concept visibility} refers to whether the image contains visible evidence for a given class-specific concept, rather than whether the corresponding object region is merely present. Thus, a concept is treated as non-visible when its visual evidence is absent due to occlusion, cropping, or truncation, or when the visible attribute contradicts the class-specific concept. 

We use three visibility evaluation settings. First, \textbf{CUB-Vis} evaluates naturally occurring part visibility on the original CUB test split using keypoint annotations. Second, \textbf{CUB-Vis50} evaluates attribute-level concept visibility
on CUB with human annotations, while reducing the strong visible/non-visible
imbalance of CUB-Vis. Third, \textbf{Pet-Vis} applies the same visibility-balanced
attribute-level evaluation protocol to Oxford-IIIT Pet.

\begin{figure}[t]
\centering

\begin{subfigure}[t]{0.40\linewidth}
\centering
\includegraphics[
width=\linewidth,
height=0.20\textheight,
keepaspectratio]
{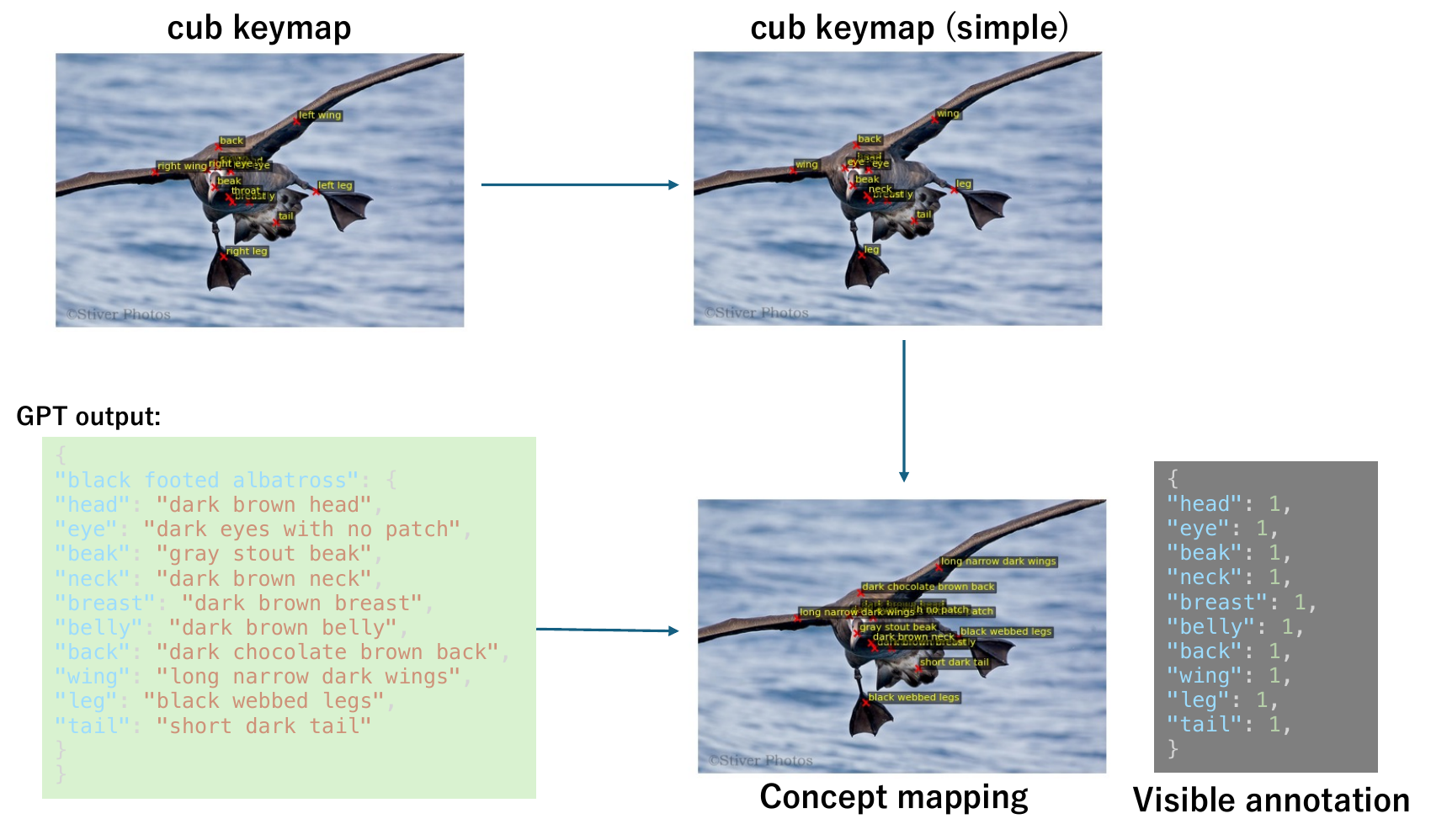}
\caption{Keypoint-to-concept mapping.}
\label{fig:cub_concept_mapping}
\end{subfigure}
\hfill
\begin{subfigure}[t]{0.27\linewidth}
\centering
\includegraphics[
width=\linewidth,
height=0.20\textheight,
keepaspectratio]
{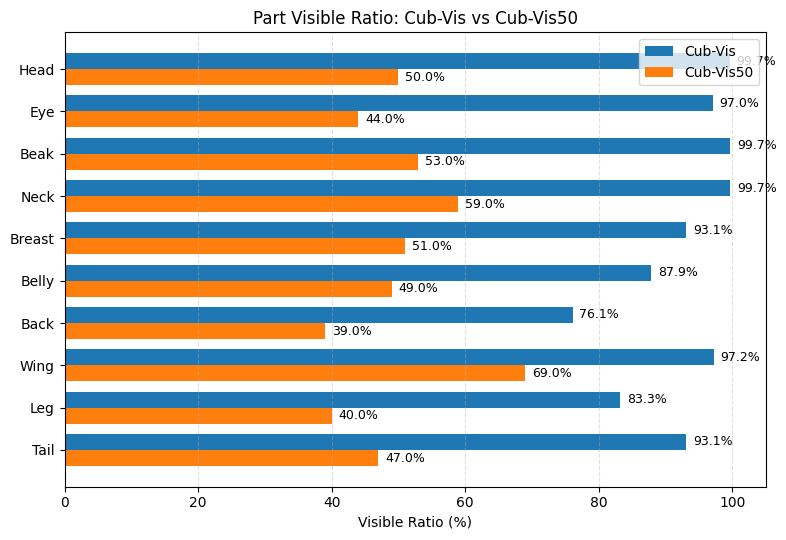}
\caption{Visibility distribution}
\label{fig:cub_visibility}
\end{subfigure}
\hfill
\begin{subfigure}[t]{0.27\linewidth}
\centering
\includegraphics[
width=\linewidth,
height=0.20\textheight,
keepaspectratio]
{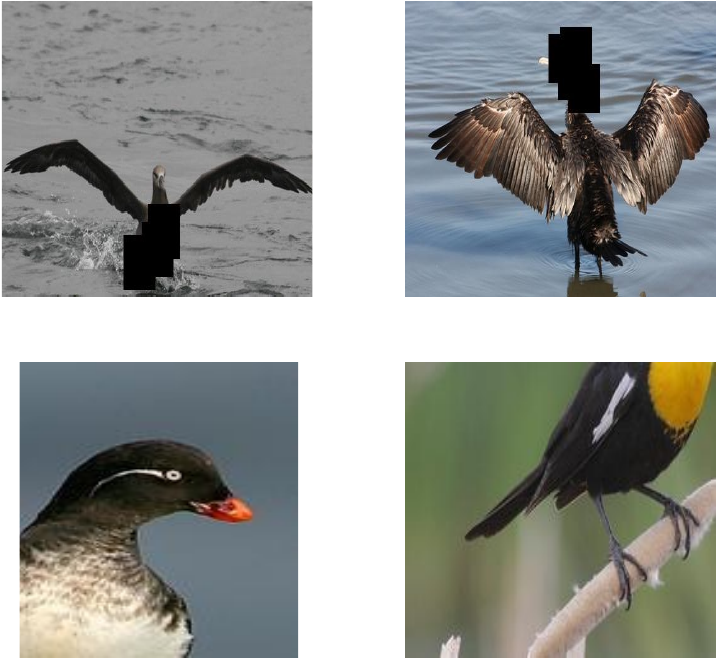}
\caption{Examples of CUB-Vis50.}
\label{fig:cub_vis50_examples}
\end{subfigure}

\vspace{-3pt}
\caption{
CUB-Vis evaluation protocol.
(a) We convert CUB keypoint visibility annotations into concept-level visibility labels.
(b) Visibility distributions of CUB-Vis and CUB-Vis50.
(c) Examples from CUB-Vis50, constructed by cropping or masking regions based on
ground-truth keypoints to balance visible and non-visible concepts.
}
\label{fig:cub_vis_overview}

\vspace{-6pt}
\end{figure}

\subsection{Natural Visibility Evaluation on CUB-Vis}
\label{sec:cub_vis}

The CUB-200-2011 dataset~\cite{wah2011caltech} provides part-level keypoint annotations. We convert these annotations into concept-level visibility labels, as illustrated in Figure~\ref{fig:cub_concept_mapping}. We first merge symmetric or redundant keypoints into ten unified semantic parts:

\texttt{[head, eye, beak, neck, breast, belly, back, wing, leg, tail]}.

For each bird class, we generate one short visual concept per part using an LLM; the prompt is shown in Appendix~\ref{sec:prompt-concept}. A concept is labeled as visible when the corresponding unified part is annotated as visible in the image, and non-visible otherwise.
CUB-Vis uses the original, unmodified CUB test split. Therefore, it evaluates whether a model can distinguish visible and non-visible part concepts under naturally occurring visibility conditions, without introducing synthetic occlusion or cropping at evaluation time. Since the labels are derived from keypoints, CUB-Vis primarily evaluates part observability at the concept level.

\subsection{Visibility Evaluation on CUB-Vis50}
\label{sec:cub_vis50}
CUB-Vis provides a natural evaluation protocol by deriving part visibility from CUB keypoints. However, this setting has two limitations. First, its visibility distribution is highly imbalanced: many parts are visible in most images, as shown by the blue bars in Figure~\ref{fig:cub_visibility}. Second, keypoint visibility only indicates whether a part is visible, and does not verify whether the corresponding class-specific concept is actually supported by the image. 
To address these limitations, we construct CUB-Vis50 as a concept-level visibility evaluation set. We select two images from each of the first 50 CUB classes, yielding 100 images in total, and crop or mask regions using ground-truth keypoints to increase non-visible cases. Each class-specific concept is manually annotated as visible, non-visible, or ambiguous. Here, non-visible includes both cases where the corresponding part is not visible and cases where the part is visible but the attribute does not match the concept. Ambiguous labels are excluded from evaluation. The resulting set contains 21 ambiguous annotations among 1,000 part labels and provides a more balanced evaluation of visible and non-visible concepts, as shown by the orange bars in Figure~\ref{fig:cub_visibility}. To assess annotation quality, an additional annotator independently annotated the same 1,000 labels under the same protocol. The agreement analysis yielded Cohen's $\kappa=0.760$, indicating substantial agreement and supporting the reliability of CUB-Vis50.

\subsection{Visibility Evaluation on Pet-Vis}
\label{sec:detail_pet_dataset}

\begin{figure}[t]
\centering
\begin{subfigure}[t]{0.44\linewidth}
\vspace{0pt}
\centering
\parbox[t][0.17\textheight][b]{\linewidth}{\centering
\includegraphics[width=\linewidth,height=0.17\textheight,keepaspectratio]{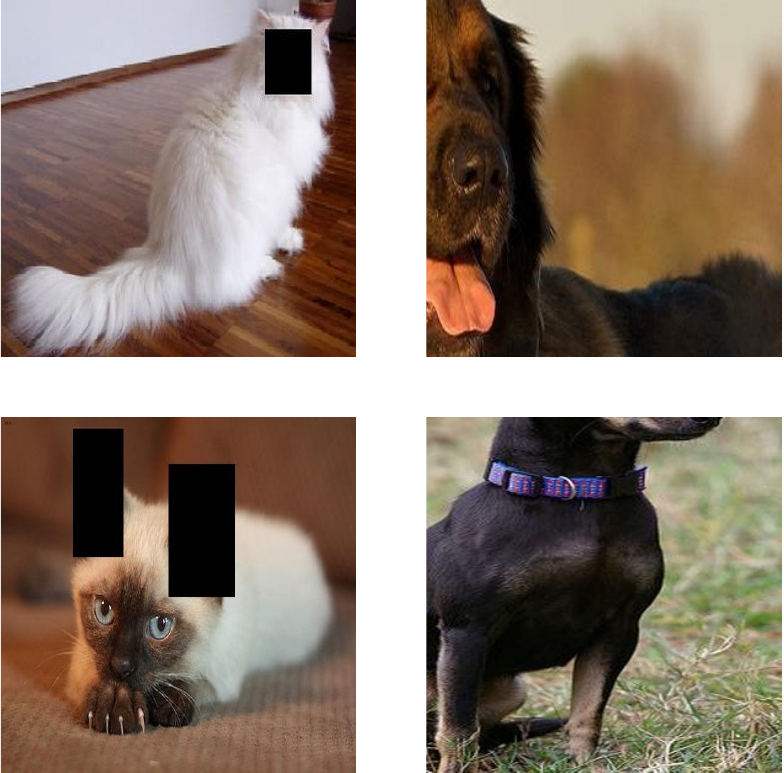}}
\caption{Examples of Pet-Vis.}
\label{fig:annotation_example02}
\end{subfigure}
\hspace{0.03\linewidth}
\begin{subfigure}[t]{0.44\linewidth}
\vspace{0pt}
\centering
\parbox[t][0.17\textheight][b]{\linewidth}{\centering
\includegraphics[width=\linewidth,height=0.17\textheight,keepaspectratio]{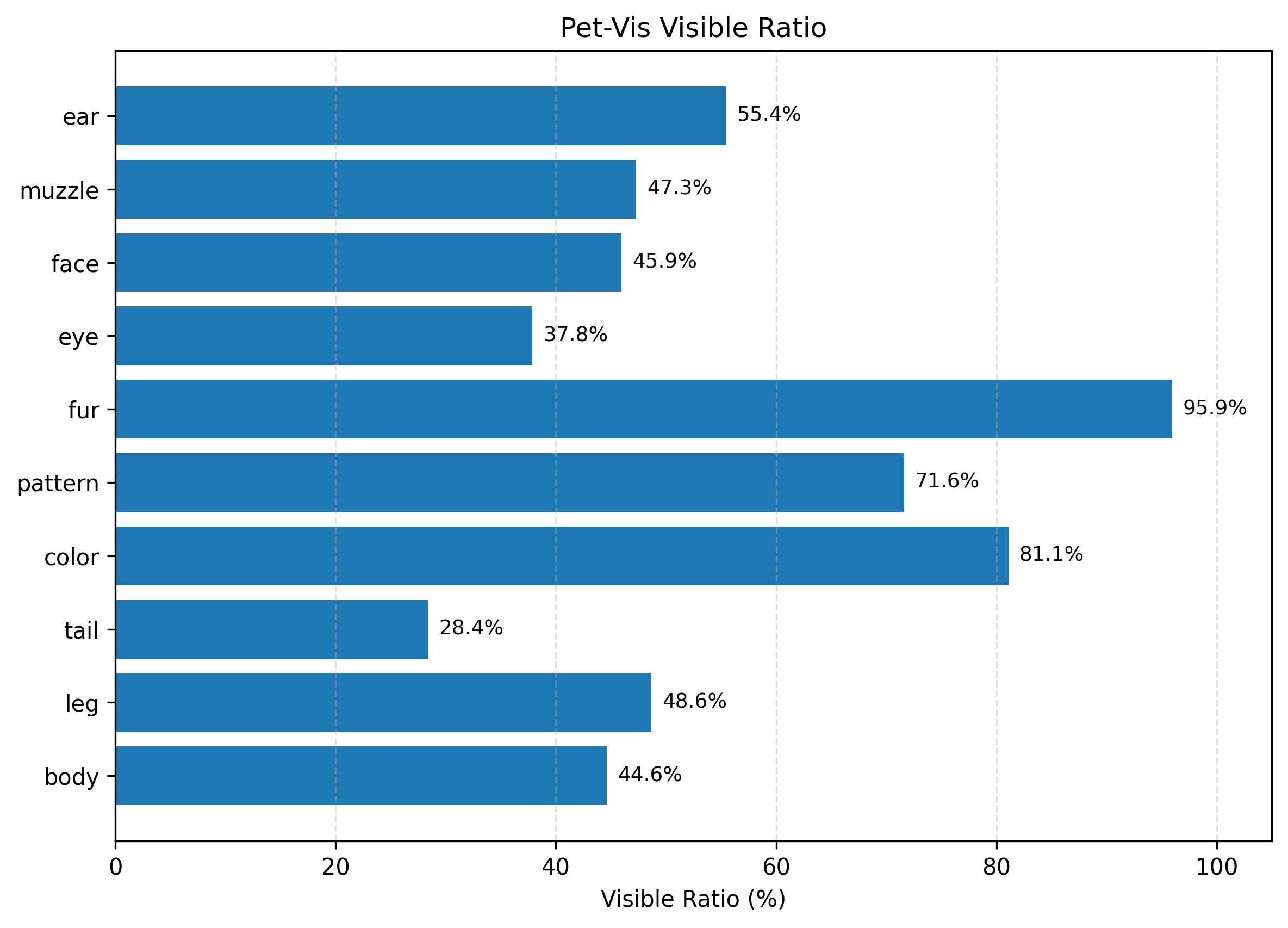}}
\caption{Concept visibility statistics.}
\label{fig:pet_visibility}
\end{subfigure}
\vspace{-3pt}
\caption{
Pet-Vis evaluation protocol.
(a) Examples of Pet-Vis images, where cropping and masking are used to increase
non-visible attribute cases.
(b) Pet-Vis provides visibility-balanced attribute-level labels for fine-grained
concept grounding.
}
\label{fig:pet_vis_overview}
\vspace{-6pt}
\end{figure}

To examine whether visibility evaluation extends beyond keypoint-annotated birds, we construct Pet-Vis on the Oxford-IIIT Pet dataset~\cite{parkhi2012cats}. Since this dataset does not provide part-level keypoints, we evaluate ten semantic attributes:

\texttt{[ear, muzzle, face, eye, fur length, coat pattern, coat color, tail, leg, body proportion]}.

For each class, an LLM generates one short concept per attribute, such as \textit{small upright ears}, \textit{short smooth coat}, or \textit{curled tail}.

We select two images from each of the 37 classes, yielding 74 images in total. To increase the number of non-visible concepts, we apply cropping or masking based on object regions predicted by LLMDet. Each attribute is manually labeled as 1 (visible), 0 (non-visible), or 0.5 (ambiguous). Ambiguous labels are excluded from the evaluation. The resulting set contains 58 ambiguous annotations among 740 labels. Figure~\ref{fig:pet_visibility} summarizes the concept-level visibility distribution.

\subsection{Metrics}
\label{sec:evaluation_metrics}

For each test image, we compute confidence scores for the ten concepts associated with the ground-truth class. A model is expected to assign higher scores to visible concepts than to non-visible concepts. We evaluate this behavior using AUROC and FPR95. AUROC measures the overall separation between visible and non-visible concepts. FPR95 measures the false positive rate for non-visible concepts when the true positive rate for visible concepts is fixed at 95\%. Ambiguous labels are excluded from both metrics.

In addition to concept-level visibility evaluation, we report standard classification accuracy on the corresponding test split. Classification is performed using the inference rule described in Section~\ref{sec:inference_score}. The manually annotated or keypoint-derived visibility labels described in this section are used only for evaluation, not as inputs at inference time.

\subsection{Zero-shot Evaluation}
\label{sec:heldout_eval}

We also evaluate whether visibility-aware learning transfers to categories not seen during fine-tuning. For each dataset, we split classes into seen and unseen classes. Models are fine-tuned on the seen classes and evaluated on the unseen classes. We report classification accuracy, AUROC, and FPR95 on the corresponding visibility evaluation sets. This setting serves as a diagnostic test of whether the learned concept-grounding behavior generalizes beyond the training categories.

\section{Experiments}

We evaluate the proposed method from three perspectives: (i) classification performance, (ii) separation between visible and non-visible concepts, and (iii) transfer to held-out classes. Unless otherwise stated, we use the protocols
defined in Section~\ref{sec:evaluation_protocol}: CUB-Vis for natural keypoint-derived visibility evaluation, and CUB-Vis50 and Pet-Vis for visibility-balanced concept- and attribute-level evaluation with manual annotations.

\noindent\textbf{Implementation Details.}
We generate class-specific textual concepts using an LLM. For concept visibility estimation during training, we employ Qwen3-VL-4B~\cite{bai2025qwen3vltechnicalreport}, which predicts the probability that each concept is visible in a given image. The LVLM is used only offline to provide pseudo-labels for training; inference requires only the fine-tuned dual-encoder VLM. We use CLIP ViT-B/16 as the main backbone and fine-tune it for 10 epochs. Unless otherwise specified, we set $\lambda_{\mathrm{inv}} = 6.0$. To isolate the effect of visibility modeling, we compare against a variant that treats all concepts as fully visible, denoted as \textit{Ours ($p=1$)}. Detailed implementation settings are provided in Appendix~\ref{sec:impl_details_extended}. Unless otherwise stated, all fine-tuning experiments use a mixture of original
training images and part-aware augmented images, as described in
Section~\ref{sec:part_aware_augmentation}.

\begin{table}[t]
\centering
\scriptsize
\setlength{\tabcolsep}{1.8pt}
\newcommand{\std}[1]{\raisebox{0.35ex}{\tiny $\pm$#1}}
\resizebox{\linewidth}{!}{%
\begin{tabular}{lccccc|ccc}
\toprule
& \multicolumn{3}{c}{CUB / CUB-Vis}
& \multicolumn{2}{c}{CUB-Vis50}
& \multicolumn{3}{c}{Pet / Pet-Vis} \\
\cmidrule(lr){2-4} \cmidrule(lr){5-6} \cmidrule(lr){7-9}
Method
& Acc $\uparrow$ & AUROC $\uparrow$ & FPR95 $\downarrow$
& AUROC $\uparrow$ & FPR95 $\downarrow$
& Acc $\uparrow$ & AUROC $\uparrow$ & FPR95 $\downarrow$ \\
\midrule
Zero-shot
& 57.52 & 58.15 & 85.12
& 65.93 & 63.08
& 89.51 & 60.87 & 71.27 \\

FLYP
& 74.95\std{0.06} & 55.60\std{0.35} & 86.56\std{0.31}
& 66.18\std{0.32} & 63.10\std{1.06}
& 91.46\std{0.70} & 61.28\std{0.02} & 69.92\std{0.50} \\

DEAL
& 57.65\std{0.01} & 58.14\std{0.01} & 85.01\std{0.02}
& 66.13\std{0.12} & 63.12\std{0.12}
& 89.81\std{0.54} & 60.33\std{0.11} & 72.93\std{1.65} \\

Ours ($p{=}1$)
& 79.18\std{0.03} & 49.88\std{0.22} & 92.09\std{0.25}
& 58.66\std{0.65} & 73.06\std{0.49}
& 94.19\std{0.24} & 57.76\std{1.72} & 76.76\std{3.23} \\

Ours
& \textbf{80.74}\std{0.22} & \textbf{68.24}\std{0.14} & \textbf{74.09}\std{0.31}
& \textbf{83.05}\std{0.41} & \textbf{39.31}\std{1.20}
& \textbf{94.71}\std{0.09} & \textbf{83.21}\std{0.14} & \textbf{44.31}\std{0.60} \\
\bottomrule
\end{tabular}%
}
\vspace{4pt}
\caption{Concept visibility prediction performance on CUB and Pet datasets. Results are reported as mean and standard deviation over three runs.
Higher Acc and AUROC and lower FPR95 indicate better performance.}
\label{tab:visibility_results}
\end{table}

\begin{table}[t]
\centering
\scriptsize
\setlength{\tabcolsep}{1.8pt}
\newcommand{\std}[1]{\raisebox{0.35ex}{\tiny $\pm$#1}}
\resizebox{\linewidth}{!}{%
\begin{tabular}{lccccc|ccc}
\toprule
& \multicolumn{3}{c}{CUB / CUB-Vis}
& \multicolumn{2}{c}{CUB-Vis50}
& \multicolumn{3}{c}{Pet / Pet-Vis} \\
\cmidrule(lr){2-4} \cmidrule(lr){5-6} \cmidrule(lr){7-9}
Method
& Acc $\uparrow$ & AUROC $\uparrow$ & FPR95 $\downarrow$
& AUROC $\uparrow$ & FPR95 $\downarrow$
& Acc $\uparrow$ & AUROC $\uparrow$ & FPR95 $\downarrow$ \\
\midrule
Zero-shot
& 67.28 & 58.22 & 85.02
& 65.93 & 63.08
& 92.34 & 59.74 & 71.33 \\

FLYP
& 67.60\std{0.05} & 54.78\std{0.01} & 86.91\std{0.02}
& 66.77\std{0.25} & 61.37\std{0.75}
& 93.62\std{0.00} & 57.77\std{0.17} & 72.29\std{0.93} \\

DEAL
& 53.77\std{1.09} & 52.06\std{0.95} & 87.15\std{0.73}
& 60.27\std{0.32} & 70.89\std{0.13}
& 90.11\std{0.05} & 57.48\std{0.27} & 71.56\std{0.32} \\

Ours ($p{=}1$)
& 67.55\std{0.02} & 51.23\std{0.12} & 91.13\std{0.14}
& 59.64\std{0.28} & 69.67\std{0.27}
& 94.92\std{0.11} & 55.02\std{0.90} & 78.70\std{0.47} \\

Ours
& \textbf{67.67}\std{0.15} & \textbf{64.02}\std{0.13} & \textbf{78.81}\std{0.10}
& \textbf{77.96}\std{0.05} & \textbf{47.21}\std{0.61}
& \textbf{95.19}\std{0.26} & \textbf{78.49}\std{0.63} & \textbf{47.57}\std{1.24} \\
\bottomrule
\end{tabular}%
}
\vspace{4pt}
\caption{
Zero-shot evaluation on unseen classes.
For each dataset, classes are evenly split, where the first half is treated as unseen and the remaining half as seen. 
ACC is measured on the standard test splits of CUB and Pet for unseen classes.
AUROC and FPR95 are evaluated on dedicated visibility benchmarks:
CUB-Vis, CUB-Vis50, and Pet-Vis (Unseen).
}
\label{tab:zero_shot_results}
\end{table}

\subsection{Accuracy and Concept Grounding}
We evaluate our method's performance on downstream recognition tasks, focusing on both overall classification accuracy and the model's ability to ground predictions in visible evidence. Table~\ref{tab:visibility_results} summarizes the results on the CUB and Pet datasets. 

\noindent\textbf{Classification Performance.}
Our visibility-aware fine-tuning achieves the best classification accuracy among all compared methods.
FLYP improves classification accuracy over zero-shot CLIP by leveraging class-name supervision, but shows limited performance gains. Incorporating concept-level supervision leads to further improvements. Explicitly modeling concept visibility yields the best classification performance.

\noindent\textbf{Mitigation of Concept-Level Hallucination.}
The zero-shot CLIP baseline shows limited ability to distinguish visible and non-visible concepts. FLYP improves classification accuracy, but because it does not perform concept-level learning, AUROC and FPR95 do not improve compared to the zero-shot baseline.  Methods that incorporate concept-level supervision without visibility modeling (e.g., DEAL and our variant with $p=1.0$) actually degrade visibility separation performance. This confirms that forcing a model to align image embeddings with non-visible parts reinforces hallucination and weakens semantic consistency.
In contrast, our proposed method significantly outperforms all baselines in AUROC and FPR95. 

These results demonstrate that incorporating concept visibility yields predictions grounded in visible evidence while improving classification accuracy.

\subsection{Zero-Shot Performance on Unseen Classes}
To assess the robustness of our visibility-aware representations, we conduct zero-shot evaluation on unseen categories.
As shown in Table~\ref{tab:zero_shot_results}, our method achieves higher AUROC and lower FPR95 than prior approaches.
This demonstrates that modeling concept visibility enables more reliable semantic grounding even for novel categories.
Furthermore, our method achieves higher classification accuracy on unseen classes, indicating that visibility-aware learning leads to more robust and transferable visual-language representations.

\begin{figure}[t]
  \centering
  \begin{subfigure}[t]{0.48\linewidth}
    \centering
    \includegraphics[width=\linewidth]{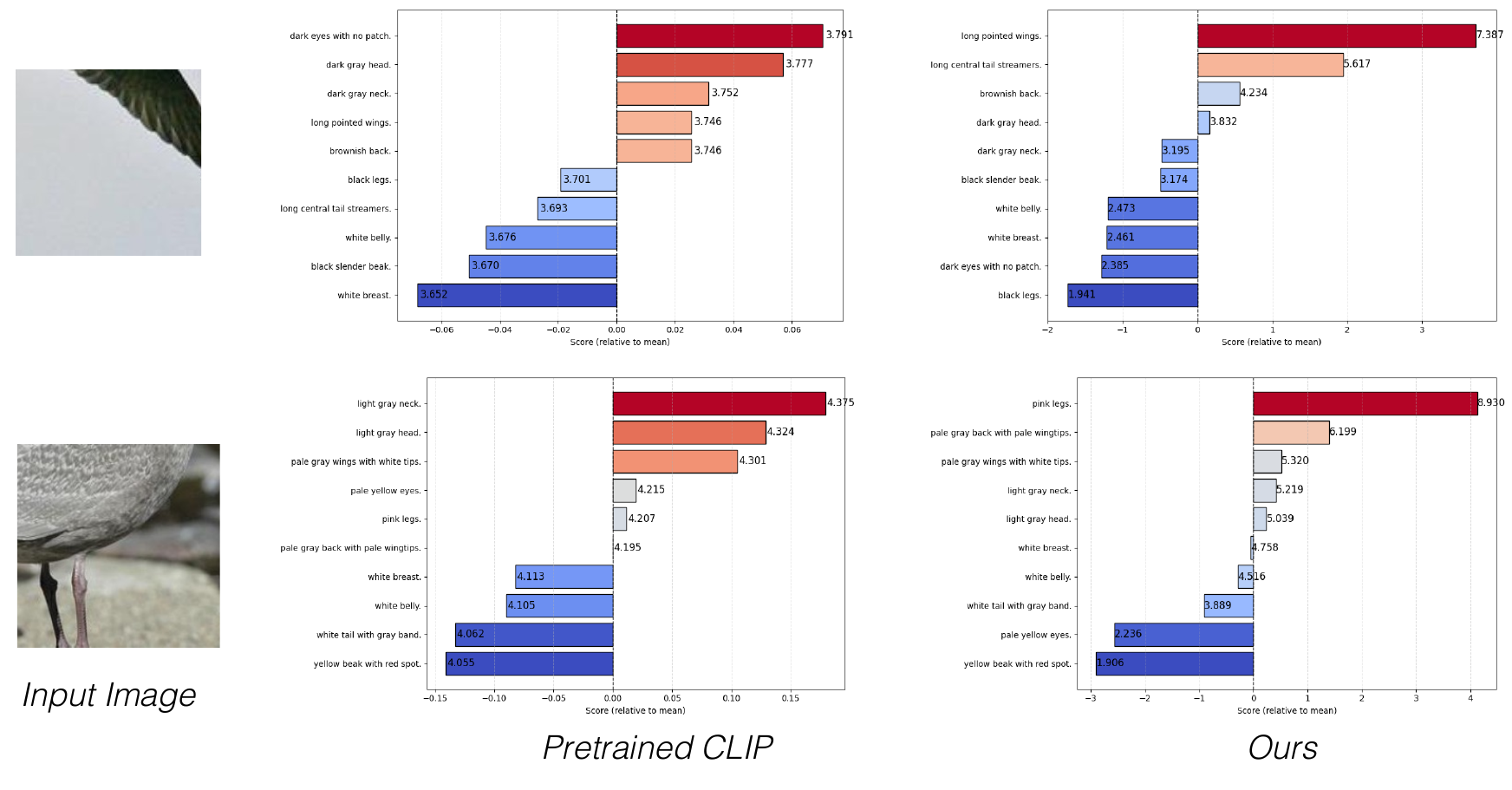}
    \caption{Concept-score comparison.}
    \label{fig:qual_concept_scores}
  \end{subfigure}
  \hfill
  \begin{subfigure}[t]{0.48\linewidth}
    \centering
    \includegraphics[width=\linewidth]{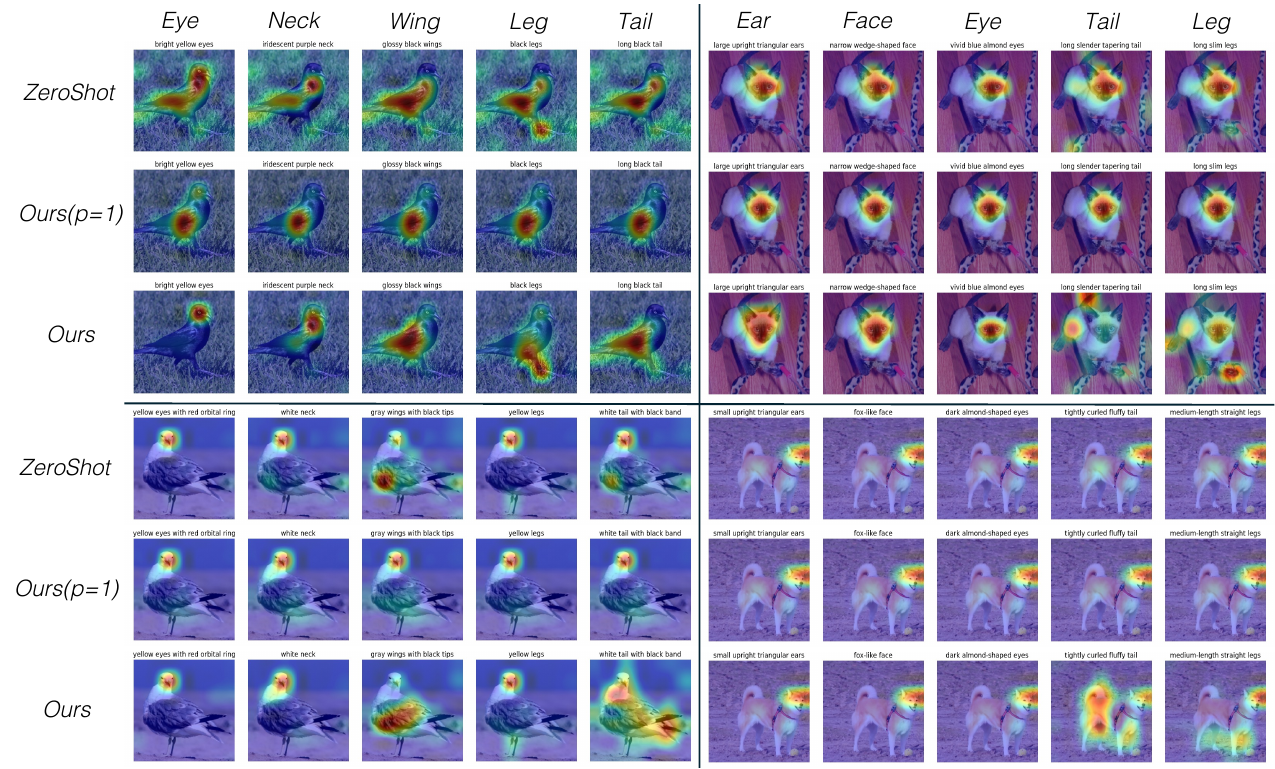}
    \caption{Grad-CAM visualization.}
    \label{fig:qual_gradcam}
  \end{subfigure}
  \caption{
  Qualitative comparison of concept-level grounding.
  (a) Pretrained CLIP assigns high scores to non-visible concepts, whereas our method suppresses such responses and emphasizes visible concepts.
  (b) Grad-CAM visualizations show that our method attends more consistently to regions corresponding to the queried visible concepts, while reducing activation on non-visible or irrelevant parts.
  }
  \label{fig:qualitative_results}
\end{figure}

\subsection{Performance on Other Architectures}

\begin{table}[t]
\centering
\scriptsize
\setlength{\tabcolsep}{1.6pt}
\providecommand{\std}[1]{\raisebox{0.35ex}{\tiny $\pm$#1}}

\textbf{(a) CLIP ViT-B/32}

\vspace{2pt}
\resizebox{\linewidth}{!}{%
\begin{tabular}{lccccc|ccc}
\toprule
& \multicolumn{3}{c}{CUB / CUB-Vis}
& \multicolumn{2}{c|}{CUB-Vis50}
& \multicolumn{3}{c}{Pet / Pet-Vis} \\
\cmidrule(lr){2-4} \cmidrule(lr){5-6} \cmidrule(lr){7-9}
Method
& Acc $\uparrow$ & AUROC $\uparrow$ & FPR95 $\downarrow$
& AUROC $\uparrow$ & FPR95 $\downarrow$
& Acc $\uparrow$ & AUROC $\uparrow$ & FPR95 $\downarrow$ \\
\midrule
Zero-shot
& 54.09 & 58.73 & 85.64
& 65.55 & 66.24
& 86.56 & 62.29 & 69.68 \\

FLYP
& 66.64\std{0.02} & 56.08\std{0.31} & 86.86\std{0.17}
& 63.93\std{0.28} & 63.25\std{0.34}
& 89.38\std{0.06} & 65.17\std{0.20} & 63.29\std{0.08} \\

Ours ($p{=}1$)
& 72.28\std{0.05} & 54.30\std{0.26} & 87.05\std{0.05}
& 55.80\std{0.05} & 73.29\std{0.28}
& 91.97\std{0.06} & 59.80\std{0.39} & 75.49\std{1.15} \\

Ours
& \textbf{73.41}\std{0.21} & \textbf{66.42}\std{0.09} & \textbf{75.33}\std{0.10}
& \textbf{80.65}\std{0.25} & \textbf{41.82}\std{0.31}
& \textbf{92.33}\std{0.06} & \textbf{84.63}\std{0.38} & \textbf{47.26}\std{0.00} \\
\bottomrule
\end{tabular}%
}

\vspace{6pt}
\textbf{(b) SigLIP}

\vspace{2pt}
\resizebox{\linewidth}{!}{%
\begin{tabular}{lccccc|ccc}
\toprule
& \multicolumn{3}{c}{CUB / CUB-Vis}
& \multicolumn{2}{c|}{CUB-Vis50}
& \multicolumn{3}{c}{Pet / Pet-Vis} \\
\cmidrule(lr){2-4} \cmidrule(lr){5-6} \cmidrule(lr){7-9}
Method
& Acc $\uparrow$ & AUROC $\uparrow$ & FPR95 $\downarrow$
& AUROC $\uparrow$ & FPR95 $\downarrow$
& Acc $\uparrow$ & AUROC $\uparrow$ & FPR95 $\downarrow$ \\
\midrule
Zero-shot
& 71.19 & 45.79 & 91.57
& 65.96 & 62.20
& 94.19 & 66.75 & 65.13 \\

FLYP
& 81.23\std{0.16} & 47.08\std{0.13} & 90.79\std{0.28}
& 63.46\std{0.44} & 64.53\std{0.65}
& 95.30\std{0.13} & 67.64\std{0.04} & 67.29\std{0.80} \\

Ours ($p{=}1$)
& 82.84\std{0.15} & 51.21\std{0.16} & 89.90\std{0.53}
& 53.29\std{0.15} & 76.96\std{0.16}
& 95.33\std{0.14} & 48.24\std{1.34} & 86.13\std{0.11} \\

Ours
& \textbf{83.29}\std{0.02} & \textbf{70.38}\std{0.02} & \textbf{74.10}\std{0.05}
& \textbf{84.67}\std{0.22} & \textbf{37.30}\std{0.35}
& \textbf{95.53}\std{0.04} & \textbf{88.90}\std{0.10} & \textbf{31.06}\std{0.35} \\
\bottomrule
\end{tabular}%
}

\vspace{4pt}
\caption{
Concept visibility prediction performance with different vision-language backbones.
For CUB, Acc is evaluated on the original CUB classification task, while AUROC and FPR95 are evaluated on CUB-Vis and CUB-Vis50.
For Pet, Acc is evaluated on the original Pet classification task, while AUROC and FPR95 are evaluated on Pet-Vis.
}
\label{tab:performance_backbones_with_cubvis}
\end{table}

We also evaluate whether the same trend holds across VLM backbones. As shown in Table~\ref{tab:performance_backbones_with_cubvis}, our method
improves both classification accuracy and visibility metrics for CLIP ViT-B/32
and SigLIP~\cite{Zhai_2023_ICCV}. This suggests that visibility-aware learning
is not tied to a specific backbone architecture.

\subsection{Qualitative Results}

Figure~\ref{fig:qualitative_results} provides qualitative evidence that our method reduces concept-level hallucination and improves concept grounding.

\textbf{Concept-score comparison.}
Figure~\ref{fig:qual_concept_scores} shows that pretrained CLIP assigns high scores to concepts that are not visually present.
In the top example, where only the wing is visible, CLIP produces high responses for unrelated concepts such as eyes.
Similarly, in the bottom example, although only the body and legs are visible, CLIP incorrectly assigns the highest scores to concepts such as neck and head.
In contrast, our method assigns higher scores to concepts that are actually visible in the image.
This demonstrates that visibility-aware training aligns concept scores with visual evidence and suppresses responses to non-visible concepts.

\textbf{Grad-CAM visualization.}
Figure~\ref{fig:qual_gradcam} further presents Grad-CAM~\cite{selvaraju2017grad} visualizations for pretrained CLIP, Ours ($p=1$), and the proposed method.
When trained with Ours ($p=1$), the model tends to align with non-visible concepts, leading to degraded localization compared with the pretrained model.
In contrast, our method encourages alignment with visually supported concepts, resulting in localization that is preserved or even improved relative to pretrained CLIP.
Together, these qualitative results indicate that the improved concept scores are grounded in image evidence rather than class-level priors.

\subsection{Analysis}

\begin{table}[t]
\centering
\scriptsize
\setlength{\tabcolsep}{3pt}
\captionsetup[subtable]{aboveskip=0pt,belowskip=1pt}
\begin{subtable}{\linewidth}
\centering
\caption{LVLM visibility estimation.}
\label{tab:lvlm_label_quality}
\vspace{2pt}
\begin{tabular}{lcccc}
\toprule
 & \multicolumn{2}{c}{CUB-Vis50} & \multicolumn{2}{c}{Pet-Vis} \\
\cmidrule(lr){2-3} \cmidrule(lr){4-5}
Model & AUROC $\uparrow$ & Strict Acc  $\uparrow$ & AUROC $\uparrow$ & Strict Acc  $\uparrow$ \\
\midrule
Qwen3-VL-2B & 70.91 & 2.00  & 83.96 & 18.91 \\
Qwen3-VL-4B & \textbf{79.53} & \textbf{17.00} & 86.08 & \textbf{29.73} \\
Qwen3-VL-8B & 76.89 & 15.00 & \textbf{87.82} & 24.32 \\
\bottomrule
\end{tabular}
\end{subtable}

\vspace{6pt}
\begin{subtable}{\linewidth}
\centering
\caption{Downstream performance with LVLM-generated labels.}
\label{tab:lvlm_label_downstream}
\vspace{2pt}
\begin{tabular}{lccc|ccc}
\toprule
\multirow{2}{*}{Visible Label} 
& \multicolumn{3}{c|}{CUB / CUB-Vis50} 
& \multicolumn{3}{c}{Pet / Pet-Vis} \\
\cmidrule(lr){2-4} \cmidrule(lr){5-7}
& ACC $\uparrow$ & AUROC $\uparrow$ & FPR95 $\downarrow$
& ACC $\uparrow$ & AUROC $\uparrow$ & FPR95 $\downarrow$ \\
\midrule
Qwen3-VL-2B & 78.18 & 77.00 & 46.11 & 94.45 & 78.99 & 50.28 \\
Qwen3-VL-4B & \textbf{80.74} & \textbf{83.05} & \textbf{39.31} 
& \textbf{94.71} & \textbf{83.21} & 44.31 \\
Qwen3-VL-8B & \underline{79.75} & \underline{82.40} & \underline{41.66} 
& \underline{94.62} & \underline{81.85} & \textbf{43.39} \\
\bottomrule
\end{tabular}
\end{subtable}
\vspace{2pt}
\caption{
Analysis of LVLM-generated visibility labels.
(a) We evaluate the visibility estimation quality of different LVLMs on CUB-Vis50
and Pet-Vis. Strict Acc is computed per image as a strict separation metric, where
the minimum score of visible concepts must exceed the maximum score of
non-visible concepts.
(b) We evaluate downstream performance when visibility labels generated by each
LVLM are used for training.
}
\label{tab:lvlm_label_analysis}
\end{table}

\textbf{Analysis of LVLM Visible-Label Quality.}
Table~\ref{tab:lvlm_label_quality} evaluates the LVLMs used to generate
visibility pseudo-labels. We use the same prompt as in training and report AUROC
and Strict Acc, where Strict Acc measures the proportion of images for which all
visible concepts score higher than all non-visible concepts. The results show that
LVLMs provide useful coarse rankings, but their low Strict Acc indicates that the
generated pseudo-labels are still noisy. The best LVLM also varies across
benchmarks and metrics.

Table~\ref{tab:lvlm_label_downstream} shows downstream performance when
training with visibility labels generated by each LVLM. Despite noisy
pseudo-labels, visibility-aware learning remains effective, and better label quality
generally leads to stronger performance. This suggests that the proposed objective
is robust to noisy visibility supervision.

\begin{figure}[t]
  \centering
  \begin{center}
  \includegraphics[width=0.65\linewidth]{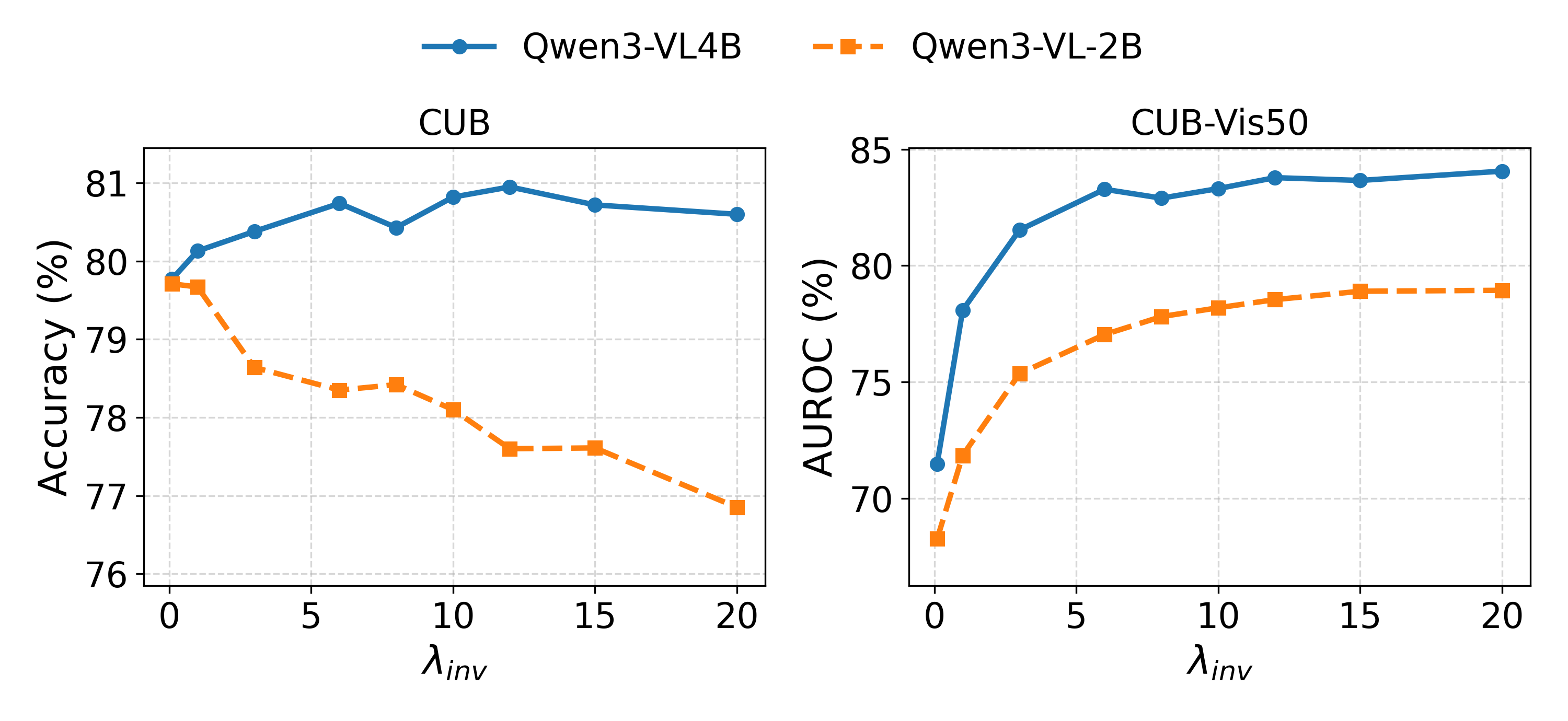}
  \vspace*{-1cm}
\end{center}
\vspace{2pt}
  \caption{Effect of $\lambda_{inv}$ on classification accuracy (CUB) and concept visibility separation (CUB-Vis50).}
  \label{fig:compare_lambda}
\end{figure}

\noindent
\textbf{Effect of \texorpdfstring{$\lambda_{\mathrm{inv}}$}{lambda-inv}.}
Figure~\ref{fig:compare_lambda} shows the effect of the hyperparameter $\lambda_{inv}$, varied from 0.1 to 20, on both classification accuracy (ACC) and concept-level discrimination (AUROC) on the CUB dataset (CUB-test and CUB-Vis50). The left panel presents ACC, while the right panel shows AUROC.
We observe that AUROC consistently improves as $\lambda_{inv}$ increases. This trend is expected, as Eq.~\ref{eq:soft_vis_ctr} explicitly increases the penalty on non-visible concepts, thereby enhancing the separation between visible and non-visible concepts.
In contrast, ACC exhibits different behaviors depending on the quality of visibility labels. When using high-quality labels (4B), increasing $\lambda_{inv}$ leads to improved classification performance. However, with lower-quality labels (2B), ACC degrades as $\lambda_{inv}$ increases. This is because noisy visibility labels introduce incorrect supervision, causing the model to suppress features corresponding to actually visible concepts.
These results highlight that the effectiveness of the proposed visibility-aware suppression critically depends on the quality of visibility estimation. When accurate visibility labels are available, a larger $\lambda_{inv}$ is beneficial for both concept-level discrimination and classification performance.

\begin{table}[t]
\centering
\scriptsize
\setlength{\tabcolsep}{2pt}
\providecommand{\std}[1]{\raisebox{0.35ex}{\tiny $\pm$#1}}
\resizebox{\linewidth}{!}{%
\begin{tabular}{lccccc|ccc}
\toprule
& \multicolumn{3}{c}{CUB / CUB-Vis}
& \multicolumn{2}{c}{CUB-Vis50}
& \multicolumn{3}{c}{Pet / Pet-Vis} \\
\cmidrule(lr){2-4} \cmidrule(lr){5-6} \cmidrule(lr){7-9}
Method
& Acc $\uparrow$ & AUROC $\uparrow$ & FPR95 $\downarrow$
& AUROC $\uparrow$ & FPR95 $\downarrow$
& Acc $\uparrow$ & AUROC $\uparrow$ & FPR95 $\downarrow$ \\
\midrule
Zero-shot 
& 57.52 & 58.15 & 85.12 
& 65.93 & 63.08
& 89.51 & 60.87 & 71.27 \\

FLYP 
& 73.43\std{0.11} & 56.80\std{0.16} & 85.64\std{0.12}
& 66.27\std{0.36} & 61.87\std{0.97}
& 94.41\std{0.00} & 61.21\std{0.27} & 70.25\std{0.02} \\

Ours ($p{=}1$) 
& 74.36\std{0.09} & 53.65\std{0.41} & 89.19\std{0.10}
& 60.64\std{0.26} & 67.45\std{0.86}
& 94.34\std{0.06} & 60.11\std{0.96} & 70.82\std{0.40} \\

Ours 
& \textbf{75.10}\std{0.45} & \textbf{65.56}\std{0.02} & \textbf{77.75}\std{0.00}
& \textbf{68.40}\std{0.64} & \textbf{55.50}\std{1.35}
& \textbf{94.66}\std{0.04} & \textbf{66.72}\std{0.13} & \textbf{57.12}\std{0.10} \\
\bottomrule
\end{tabular}%
}
\vspace{4pt}
\caption{
Classification and concept visibility performance on CUB and Pet datasets \textbf{without data augmentation}.
Higher Acc and AUROC and lower FPR95 indicate better performance.
}
\label{tab:no_aug_results}
\end{table}

\noindent \textbf{Effect of part-aware augmentation.
} We further evaluate the effect of part-aware augmentation in Table~\ref{tab:no_aug_results}. The results show that our visibility-aware objective remains effective
even without augmentation, while part-aware augmentation further improves both
classification accuracy and concept visibility separation by exposing the model to
more diverse visibility conditions.

\section{Limitations}
Our benchmarks are diagnostic and relatively small, and CUB-Vis50 and Pet-Vis
use crop/mask transformations to reduce visibility imbalance. However, our gains
also hold on CUB-Vis, which uses the original CUB test split without synthetic
edits, and remain effective without part-aware augmentation. Our training also
requires offline LVLM inference, and the LLM-generated concepts may contain
redundant or weakly discriminative attributes.

\section{Conclusion}
In this paper, we studied concept-level hallucination in VLMs and proposed a
visibility-aware concept learning framework. By using per-image concept
visibility scores, our method encourages alignment with visually supported
concepts while suppressing non-visible ones. We further introduced CUB-Vis,
CUB-Vis50, and Pet-Vis to evaluate whether concept-level predictions are
grounded in visible evidence.
Experiments on CUB and Oxford-IIIT Pet demonstrate consistent improvements in AUROC and FPR95 while preserving or improving classification accuracy. These results show that visibility is a critical factor for reliable concept-level adaptation of VLMs.

\bibliographystyle{splncs04}
\bibliography{main}

\clearpage
\appendix
\section{Method Details}

\subsection{Class-Specific Concept Generation}
\label{sec:prompt-concept}

For both CUB and Oxford-IIIT Pet, we generate class-specific visual concepts using GPT-5 in a text-only manner.
Given a class name and a dataset-specific set of semantic parts, GPT-5 produces
one short visual concept for each part.
For CUB, we use bird body parts such as the head, beak, wings, and tail,
whereas for Pet we use animal parts such as the head, ears, eyes, muzzle,
body, legs, and tail.
This procedure allows us to construct concept-level supervision at scale
without manually designing concepts for every class.
Figure~\ref{fig:concept_prompt} shows the prompt used for CUB concept generation;
we use the same format for Pet by replacing the expert role, class name, and
semantic part list with the corresponding pet-specific ones.
For example, for the class \textit{Black-footed Albatross},
GPT-5 generates concepts such as
\textit{dark brown head}, \textit{grayish stout beak},
and \textit{long narrow dark wings}.

\begin{figure}[t]
\centering
\begin{tcolorbox}[
colback=gray!8,
colframe=gray!50,
boxrule=0.3pt,
arc=2pt,
left=4pt,right=4pt,top=4pt,bottom=4pt,
width=0.95\linewidth
]
\footnotesize
\textbf{Prompt}

\medskip
You are an expert ornithologist and fine-grained vision researcher.

\medskip
\textbf{Task.}
Given a bird class name, generate \emph{visual concepts} for that bird,
conditioned on the following 10 body parts:

\begin{quote}
["head", "eyes", "beak", "neck", "breast", "belly", "back", "wings", "legs", "tail"]
\end{quote}

\textbf{Rules.}
\begin{enumerate}
\item For each body part, always output a value.
\item Each value must be a short natural phrase including the body part name.
\item Each description should be at most 7 words.
\item Avoid redundancy and emphasize the most distinctive parts.
\item Output strictly in JSON format with all 10 keys present.
\item Output only a single JSON object and nothing else. No explanations and no backticks.
\end{enumerate}

\textbf{Example} (class: \texttt{"Black-footed Albatross"}):
\begin{verbatim}
{
"head": "dark brown head",
"eyes": "dark eyes with no patch",
"beak": "grayish stout beak",
"neck": "dark brown neck",
"breast": "dark brown breast",
"belly": "dark brown belly",
"back": "dark chocolate brown back",
"wings": "long narrow dark wings",
"legs": "black webbed legs",
"tail": "short dark tail"
}
\end{verbatim}

Now generate the output for: \verb|{class_name}|
\end{tcolorbox}
\vspace{-4pt}
\caption{
Prompt used to generate class-specific visual concepts.
This example shows the CUB prompt; the Pet prompt follows the same format
with pet-specific body parts and expert role.
}
\label{fig:concept_prompt}
\end{figure}

\subsection{Visibility Label Generation}
\label{sec:visibility_label_generation}
\noindent\textbf{LVLM for Visibility Estimation}
We obtain concept visibility scores using a large vision--language model (LVLM).
In our implementation, we use Qwen3-VL-4B, which provides a good trade-off between accuracy and inference speed.
Given an input image and a set of class-specific concepts,
the LVLM estimates the probability that each concept is visually present.

\noindent\textbf{Prompt Design}
We design a prompt that explicitly instructs the LVLM to rely only on
visual evidence and to output a visibility probability for each concept.
The prompt used in our experiments is shown in Fig.~\ref{fig:visibility_prompt}.

\begin{figure}[t]
\centering
\begin{tcolorbox}[
  colback=gray!8,
  colframe=gray!50,
  boxrule=0.3pt,
  arc=2pt,
  left=4pt,right=4pt,top=4pt,bottom=4pt
]
\footnotesize
\textbf{Prompt}

\medskip
You are given an image and a list of possible visual attributes:

\{concept\_list\}

\medskip
Your task is to estimate the probability that each attribute is \textbf{visibly present} in the image.

Base your decision strictly on visible pixels.  
Do not guess based on prior knowledge about the object class.

\medskip
\textbf{Task}

For each attribute, output the probability that it is visible in the image.

\medskip
\textbf{Visibility rules}
\begin{itemize}
\item Clearly visible $\rightarrow$ probability close to 1.0
\item Clearly not visible $\rightarrow$ probability close to 0.0
\item Uncertain $\rightarrow$ intermediate probability
\end{itemize}

\medskip
\textbf{Output format (STRICT)}

Return a table with two columns:

\begin{center}
\texttt{|Attribute|P(visible)|}
\end{center}

\begin{itemize}
\item P(visible) must be a decimal between 0.0 and 1.0
\item Output only the table
\end{itemize}
\end{tcolorbox}
\vspace{-4pt}
\caption{
Prompt used by the LVLM to estimate concept visibility probabilities.
Given an image and a list of class-specific visual concepts, the model outputs the probability that each concept is visibly present based strictly on visual evidence.
}
\label{fig:visibility_prompt}
\end{figure}

\subsection{Concept-Aware Data Augmentation Details}
\label{sec:detail_augmentation}
To generate diverse concept visibility conditions, we introduce a region-based data augmentation strategy using an open-vocabulary object detector (OVOD).
This procedure is applied offline to the training data prior to model training.
First, OVOD (LLMDet) detects semantically meaningful regions in an image. Next, we apply cropping and masking operations to the detected regions. We further apply mild appearance transformations to the entire image. Finally, we recompute concept visibility scores for the augmented images using an LVLM.

\paragraph{OVOD-based Region Detection.}
To obtain semantically meaningful regions, we employ LLMDet.
Under the open-vocabulary setting, LLMDet outputs bounding boxes corresponding to objects or their parts. For each image, we input multiple class-specific concepts as queries,
and use the resulting bounding boxes as candidate regions for augmentation.
We use only the region information and do not utilize detection labels.

\noindent \textbf{Region-aware Data Augmentation.}
We apply the following augmentations to the detected regions in a stochastic manner.
The overall procedure is summarized in Algorithm~\ref{alg:concept_aware_aug}.

\textbf{(1) Masking}  
Selected regions are filled with a constant color to remove the corresponding visual evidence.

\textbf{(2) Cropping}  
We crop the image such that selected regions are partially or fully removed,
eliminating visual evidence associated with specific concepts.

\textbf{(3) Appearance Transformation}  
We apply color jitter to the entire image with a certain probability.
This improves robustness to variations in illumination and color.
We do not apply local appearance transformations, as they may degrade image realism.

Each augmentation is applied independently,
and multiple operations may be combined for a single image.

\noindent \textbf{Visibility Re-labeling}
After augmentation, we recompute concept visibility scores using an LVLM. This allows concepts that become invisible due to augmentation
to be treated as negative samples during training.

\noindent \textbf{Effect.}
Our approach enables the generation of training samples
where concepts are intentionally non-visible,
a scenario that is rare in the original dataset.
As a result, the distribution of visible and non-visible concepts becomes more diverse,
forcing the model to rely on visual evidence rather than dataset bias.
Moreover, since our method selectively manipulates regions corresponding to concepts,
it can generate samples in which specific concepts are intentionally occluded.
This leads to semantically meaningful changes in concept visibility,
rather than arbitrary corruption of visual information.
Table~\ref{tab:aug_compare} compares our augmentation with a fully random crop-and-mask strategy.
Our concept-aware augmentation leads to substantial improvements in classification accuracy, AUROC, and FPR95,
demonstrating the effectiveness of selectively manipulating concept-relevant regions.

\begin{algorithm}[t]
\small
\caption{Concept-Aware Region Augmentation}
\label{alg:concept_aware_aug}

\KwIn{Image $x$, detected boxes $\mathcal{B}$ with labels $\mathcal{L}$, number of augmentations $N$}
\KwOut{Augmented images $\{\tilde{x}_i\}_{i=1}^{N}$}

Initialize $\mathcal{X} \leftarrow \emptyset$

\For{$i = 1$ to $N$}{
    Initialize $\tilde{x}_i \leftarrow x$

    Sample operation $a \in \{\text{mask}, \text{crop}\}$

    \uIf{$a = \text{mask}$}{
        Select a concept $c$ and its boxes $\mathcal{B}_c$ \\
        Fill $\mathcal{B}_c$ in $\tilde{x}_i$ with a constant color
    }
    \Else{
        Sample a crop region $r$ \\
        Crop $\tilde{x}_i$ using $r$ such that at least one concept remains visible and at least one is removed
    }

    Sample $u \sim \mathcal{U}(0,1)$ \\
    \If{$u < p$}{
        Apply global color jitter to $\tilde{x}_i$
    }

    Add $\tilde{x}_i$ to $\mathcal{X}$
}

\Return{$\mathcal{X}$}
\end{algorithm}

\begin{table}[t]
\centering
\small
\setlength{\tabcolsep}{4pt}
\begin{tabular}{lccc}
\toprule
 & \multicolumn{3}{c}{\textbf{CUB / CUB-Vis50}} \\
\cmidrule(lr){2-4}
\textbf{Method} & ACC $\uparrow$ & AUROC $\uparrow$ & FPR95 $\downarrow$ \\
\midrule
Random &77.46 &77.38 &46.41 \\
LLMDet-based &80.74 &83.05 &39.31 \\

\bottomrule
\end{tabular}
\caption{Comparison between random augmentation and our LLMDet-based concept-aware augmentation. Our method significantly improves classification accuracy, AUROC, and FPR95.}
\label{tab:aug_compare}
\end{table}

\section{Visibility Datasets}
Table~\ref{tab:dataset_summary} summarizes the visibility evaluation benchmarks
used in this work.
CUB-Vis is derived from the original CUB test split using part-level keypoint
visibility annotations, providing a large-scale natural-image benchmark.
However, because many bird parts are visible in most CUB images, the resulting
visibility labels are highly imbalanced.
To complement this setting, we constructed CUB-Vis50 and Pet-Vis, which provide
visibility-balanced human annotations for concept- and attribute-level visibility
evaluation.
CUB-Vis50 covers the first 50 CUB classes, whereas Pet-Vis extends the evaluation
to Oxford-IIIT Pet, allowing us to examine whether the proposed visibility-aware
formulation generalizes beyond birds.

\begin{table}[t]
\centering
\scriptsize
\setlength{\tabcolsep}{3pt}
\resizebox{\linewidth}{!}{%
\begin{tabular}{l l r r c l c}
\toprule
Benchmark & Source & \#Images & \#Labels 
& Visible / Non-visible / Ambiguous 
& Construction & $\kappa$ \\
\midrule
CUB-Vis 
& CUB test split 
& 5,794 
& 57,940 
& 53,699 / 4,241 / 0 
& Keypoint-derived 
& -- \\

CUB-Vis50 
& First 50 classes 
& 100 
& 1,000 
& 462 / 517 / 21 
& Crop/mask + human annotation 
& 0.760 \\

Pet-Vis 
& Oxford-IIIT Pet 
& 74 
& 740 
& 412 / 270 / 58 
& Crop/mask + human annotation 
& -- \\
\bottomrule
\end{tabular}%
}
\vspace{4pt}
\caption{
Summary of the visibility evaluation benchmarks.
CUB-Vis is derived from CUB keypoint annotations, whereas CUB-Vis50 and Pet-Vis provide visibility-balanced human annotations for concept- and attribute-level visibility evaluation.
}
\label{tab:dataset_summary}
\end{table}

\section{Implementation Details}
\label{sec:impl_details_extended}
\noindent\textbf{Concept-Aware Data Augmentation.}
For each input image, we generate $N=3$ augmented samples by randomly applying
region-based operations (masking or cropping) guided by concept-level detections.
We additionally apply global color jitter with probability $p=0.3$.
The augmented samples are combined with the original training images for optimization.
This augmentation explicitly increases the diversity of visible and non-visible concepts, which is critical for learning visibility-aware representations.

\noindent\textbf{Training Setup}
We adopt CLIP ViT-B/16 as the backbone model.
All models are trained using the AdamW optimizer~\cite{adamw}.
Unless otherwise specified, all experiments are conducted using a mixture of original training images and augmented samples.
We generate concept visibility labels using Qwen3-VL-4B~\cite{bai2025qwen3vltechnicalreport} for both the original training images and the augmented images.
For training, the dataset is split into training and validation sets with a ratio of 8:2.
The best model is selected based on validation accuracy.
We train the model for 10 epochs and evaluate the selected checkpoint on the test set.
We use a cosine learning rate schedule with a linear warm-up over the first 10\% of total steps.
During both training and evaluation, textual concepts are formatted as ``\{classname\} with \{concept\}.''
This prompt formulation encourages the model to associate class-specific attributes with visual evidence.
The temperature parameter is initialized to 0.1 and optimized during training.
We use different hyperparameters for each dataset, as summarized below.

\begin{table}[h]
\centering
\scriptsize
\setlength{\tabcolsep}{4pt}
\begin{tabular}{lcc}
\toprule
 & \textbf{CUB} & \textbf{PET} \\
\midrule
lr main & $2\times10^{-6}$ & $1\times10^{-6}$ \\
lr proj & $5\times10^{-6}$ & $2\times10^{-6}$ \\
weight decay (main) & $1\times10^{-3}$ & $1\times10^{-3}$ \\
weight decay (proj) & $1\times10^{-2}$ & $1\times10^{-2}$ \\
weight decay (temperature) & \multicolumn{2}{c}{$1\times10^{-6}$} \\
temperature init & \multicolumn{2}{c}{0.1} \\
\midrule
epochs & \multicolumn{2}{c}{10} \\
batch  & 32 & 16 \\
warm-up ratio & \multicolumn{2}{c}{10\% of total steps} \\
$\beta_1, \beta_2$ & \multicolumn{2}{c}{$(0.9, 0.98)$} \\
$\epsilon$ & \multicolumn{2}{c}{$1\times10^{-6}$} \\
optimizer & \multicolumn{2}{c}{AdamW~\cite{adamw}} \\
\bottomrule
\end{tabular}
\caption{Training hyperparameters for each dataset.}
\label{tab:training_hparams}
\end{table}

\noindent\textbf{Ablation Setting.}
To analyze the effect of visibility modeling, we compare our method with a variant that treats all concepts as fully visible, denoted as \textit{Ours ($p=1$)}.

\begin{table}[t]
\centering
\scriptsize
\setlength{\tabcolsep}{6pt}
\begin{tabular}{lcc}
\toprule
Aggregation & CUB Acc. $\uparrow$ & Pet Acc. $\uparrow$ \\
\midrule
Top-5    & \textbf{80.74} $\pm$ 0.22 & \textbf{94.71} $\pm$ 0.09 \\
Mean-all & 79.99 $\pm$ 0.31 & 94.49 $\pm$ 0.03 \\
\bottomrule
\end{tabular}
\vspace{2pt}
\caption{Effect of class-score aggregation for the proposed method. We report classification accuracy (\%) using Top-5 aggregation and averaging over all concept scores.}
\label{tab:aggregation_ablation}
\end{table}

\section{Ablation Study}
\subsection{Effect of Top-\texorpdfstring{$k$}{k} Aggregation}
\label{sec:aggregation_ablation}
We further analyze the inference-time aggregation rule used for classification.
As shown in Table~\ref{tab:aggregation_ablation}, Top-5 aggregation performs
slightly better than averaging over all concepts on both CUB and Pet. This
suggests that focusing on the most discriminative concepts helps reduce the
influence of weak or noisy concept scores. Therefore, we use Top-5 aggregation
in the main experiments.

\end{document}